\documentclass[11pt,twoside]{article}
\usepackage[letterpaper,margin=1in]{geometry}
\usepackage[utf8]{inputenc}
\usepackage[T1]{fontenc}
\usepackage{amsmath}
\usepackage{newtxtext,newtxmath}
\usepackage{graphicx}
\usepackage{url}
\usepackage{xcolor}
\usepackage{microtype}
\usepackage[backend=biber,style=alphabetic,natbib=true,
            maxbibnames=99,maxcitenames=2,giveninits=false,
            maxalphanames=3,minalphanames=3,
            doi=false,isbn=false,url=false]{biblatex}
\DeclareFieldFormat[article,inproceedings,incollection,misc,report]{title}{#1}

\usepackage[colorlinks=true,linkcolor=blue,citecolor=blue,urlcolor=blue]{hyperref}
\date{}
\usepackage{etoolbox}
\makeatletter
\newcommand{\compacttoc}{%
  \begingroup
  \footnotesize
  \patchcmd{\l@section}{\addvspace{1.0em \@plus\p@}}{\addvspace{0.3em}}{}{}%
  \noindent{\normalsize\bfseries Contents}\par\vspace{0.4em}%
  \@starttoc{toc}%
  \endgroup}
\makeatother
\providecommand{\Description}[1]{}

\usepackage{booktabs}
\usepackage{multirow}
\usepackage{array}
\usepackage{capt-of}
\usepackage{float}
\usepackage{algorithm}
\usepackage{algpseudocode}

\makeatletter
\renewcommand\paragraph{\@startsection{paragraph}{4}{\z@}%
  {1.5ex \@plus 0.5ex \@minus 0.2ex}%
  {-1em}%
  {\normalfont\normalsize\bfseries}}
\makeatother

\makeatletter
\newcommand\blfootnote[1]{%
  \begingroup
  \renewcommand\thefootnote{}\footnote{#1}%
  \addtocounter{footnote}{-1}%
  \endgroup}
\makeatother

\newcommand{\appword}{Appendix}
\newcommand{\appwords}{Appendices}
\newcommand{\appfigw}[1]{#1\linewidth}
\newcommand{\mainfigw}[1]{#1\linewidth}

\newenvironment{algfloat}{\begin{algorithm}[t]}{\end{algorithm}}
\newcommand{\new}[1]{#1}
\newcommand{\newcolor}{}
\newenvironment{addedtext}{}{}
\newcommand{\publiccodeurl}{https://github.com/M-hoseinpour/DiffPoison}

\newcommand{\papertitle}{How Robust are Diffusion Classifiers to Data Poisoning Attacks?}

\newcommand{\paperabstract}{%
Diffusion classifiers (DCs) classify based on class-conditional reconstruction errors and have demonstrated promising robustness to test-time adversarial attacks. However, their robustness to training-time poisoning has been unexplored beyond specific settings. In this work, we initiate a systematic study of the robustness of DCs to data poisoning. Specifically, we first conduct an assessment of DCs against targeted clean-label, backdoor, and indiscriminate poisoning attacks using accuracy-matched ResNets as a baseline. We find that both targeted clean-label and backdoor attacks are considerably less successful when applied to DCs fine-tuned from clean checkpoints, and \new{indiscriminate poisoning is also less successful in both white-box and black-box (ResNet-to-DC transfer) settings}. On the other hand, DCs do not exhibit the same level of resistance to random label flipping, since in this scenario the corrupted labels cannot be eliminated through denoising. Second, we examine \emph{why} DCs are more robust against poisoning. In this regard, we examine the decision margins of DCs and find that poisoning causes much smaller shifts in the decision margins of DCs than in ResNets, even though DCs do not have wider clean margins. We also offer evidence that this smaller margin shift cannot be fully explained by stochastic gradient obfuscation. Third, inspired by these findings, we propose DiffPoison, a targeted clean-label attack designed specifically for the DC's reconstruction-based decision mechanism. DiffPoison achieves representation collisions across multiple U-Net layers, at different noise levels. \new{We test DiffPoison across datasets and DC architectures.} With 2\% poisoned CIFAR-10 training data at $\ell_\infty=16/255$, it \new{flips 28/50 targets}, whereas existing targeted clean-label attacks succeed on at most \new{7/50 targets}. \new{Furthermore, on CIFAR-100, at the attack budget of $\ell_\infty=16/255$, it flips 28/50 targets, compared to at most 20/50 for other attacks.}
}

\begin{document}

\title{\vspace*{-30pt}\papertitle}
\author{%
  Mohammad Hosseinpour\textsuperscript{*} \and Mohammad Mahmoody\textsuperscript{*}%
}
\maketitle
\vspace{-2.2em}
\blfootnote{\textsuperscript{*}Bilkent University.
  \texttt{\{mohammad.hosein, m.mahmoody\}@bilkent.edu.tr}.
  This work was supported by the T\"UB\.ITAK 2232-A Program, Project No.\ 125C967.
      Code: {\hypersetup{urlcolor=black}\href{\publiccodeurl}{github.com/M-hoseinpour/DiffPoison}}.}
\begin{abstract}
\paperabstract
\end{abstract}
\vspace{1.5em}
{ \begingroup
\scriptsize
\linespread{0.95}\selectfont
\setlength{\parskip}{0pt}
\compacttoc
\endgroup}
\newpage

\section{Introduction}

 Diffusion models (DMs) are designed for image generation and have demonstrated powerful capabilities by starting from clean images in the forward process, adding progressively Gaussian noise, and reconstructing them with a learned neural network in the reverse process~\citep{ho2020denoising, song2021denoising, song2021score, dhariwal2021diffusion}. Diffusion models' high-quality image generation shows a deep understanding of image representations, which has motivated recent studies to use them as \emph{classifiers}, leading to diffusion classifiers (DCs). A DC model is conditioned on the correct label of images, enabling DMs to understand each class's distribution. This trained class-conditional model classifies images at inference time by conditioning on all classes and selecting the class label with the lowest reconstruction error. Additionally, DCs achieve competitive zero-shot and supervised classification accuracy \citep{clark2023text, chen2024robust}.

 Deep neural networks lie at the heart of diffusion models, and like other learned models they are susceptible to security vulnerabilities that require careful reliability checks. A class of threats called adversarial examples manipulates an image with minimal, imperceptible noise at test time to alter the model's decision~\citep{szegedy2014intriguing, biggio2013evasion, moosavi2016deepfool}. A recent line of work studies the test-time robustness of DCs \citep{chen2024robust}, reporting improved empirical robustness across several threat models. A related direction, diffusion purification, uses diffusion models to add controlled noise that preserves the image's observable content, then removes adversarial noise at test time through a denoising process before feeding the image to an arbitrary classifier \citep{nie2022diffusion, yoon2021adversarial}.

 Data poisoning is another attack type in which the attacker modifies the training set to manipulate the model's behavior during inference \citep{biggio2012poisoning, munoz2017towards}. Roots of poisoning attacks can be traced back to classical work in machine learning on malicious noise \citep{valiant1985learning,kearns1993learning,bshouty2002pac}. Data poisoning is a practical threat, as modern models are sometimes trained on large web-scraped or third-party datasets that cannot be fully inspected, and poisoning even a small fraction of the data is feasible at low cost \citep{carlini2024poisoning, goldblum2022dataset}. However, prior work connecting diffusion models and data poisoning has treated the diffusion model either as a \emph{defense} or as a \emph{generator}. \citet{hong2024certified} shows that denoising the training data with a diffusion model neutralizes clean-label poisons, yielding certified robustness for the classifier trained on it, and \citet{pan2024trojan} poisons the training data of diffusion models with BadNets and study the effect on generation. They observe that a diffusion classifier built from the poisoned model has a lower backdoor attack success rate than a ResNet-18 model. However, their evaluation is limited to a backdoor attack. To our knowledge, no prior work systematically evaluates diffusion classifiers across different poisoning attacks, and explains where their robustness comes from, or designs an adaptive attack for them, which is the focus of our main study, and leads us to three important questions:

 \begin{quote}
     \textit{How robust are diffusion classifiers to data poisoning attacks?  What makes them empirically robust? Can an adaptive attack overcome this robustness?}
 \end{quote}

\paragraph{Our contributions.} In this paper, we study the robustness of diffusion classifiers to the main threat models of data poisoning: targeted clean-label attacks \citep{shafahi2018poison}, backdoor attacks \citep{gu2017badnets}, and indiscriminate attacks \citep{fowl2021adversarial}. Each of these attack models focuses on different attack goals, knowledge, capabilities, and poison budget. Our results show that DCs are more robust than accuracy-matched ResNets across different threat models. To understand this resistance, we examine the DC's decision margin and find that poisoning causes substantially smaller decision shifts than in ResNets despite DCs not having larger clean decision margins. We hypothesize that these smaller decision shifts derive from the DC's reconstruction-based training and decision rule, which evaluates class-conditional reconstruction across multiple noise levels. (In Section~\ref{sec:diffpoison} we discuss this in more detail.)
This suggests that an effective attack must act on the internal representations that underlie the DC's decision, which motivates our attack, DiffPoison, a targeted clean-label attack based on DC models' representations.
A DC has no fixed feature space and no fixed logit head. Its representations are a function of the noise level sigma and of random Gaussian draws. A poison that collides with the target at one noise level may completely miss it at a different noise level. The attack must therefore match the target across the whole range of noise levels the DC uses at inference, and at the internal U-Net layers that drive its reconstruction, all while keeping the perturbation small enough to stay clean-label yet strong enough not to be erased by the very denoising the DC is trained to perform. DiffPoison crafts clean-label poisons that collide with the target image in the DC's own feature space, matching it across several U-Net layers and noise levels so that the collision survives the denoising process.

More specifically, we show the following:
\begingroup
  \setlength{\leftmargini}{1.5em}
\begin{itemize}
\item{\textbf{Diffusion classifiers resist existing poisoning attacks.} We analyze the performance of diffusion classifiers against different data poisoning attacks, from targeted clean-label (MetaPoison, Witches' Brew, Poison Frogs, and Bullseye Polytope) to backdoor (BadNets and Sleeper Agent) and indiscriminate attacks, and compare them with standard classifiers such as ResNets at matched clean accuracy. Existing targeted clean-label attacks flip at most \new{$7/50$} target images on CIFAR-10. The BadNets attack success rate drops from $\approx 72\%$ on ResNet-18 to $\approx 3\%$ on DCs at a $0.5\%$ poison rate. Sleeper Agent reaches attack success rate (ASR) of $39.0\%$ on DCs versus $60.8\%$ on ResNet-18 with $2\%$ poisoned data. Under indiscriminate poisoning in the black-box setting, DC accuracy decreases by only $9.8$ percentage points (compared with 86--88 points for VGG, GoogLeNet, and DenseNet), while in the white-box setting DC accuracy drops by $58.0$ percentage points compared with $82.8$ points for ResNet-18.}

\item{\textbf{Why DCs resist.} We study the robustness of diffusion classifiers in decision-making. We evaluate the robustness of DCs by their decision margins, showing that poisoning attacks shift the decision margins of ResNet models more than those of DCs, despite ResNet models having larger clean decision margins. And we also provide evidence that stochastic noise alone does not explain the observed resistance, as \new{adaptive attack} approaches such as EOT yield only marginal gain.}

\item{\textbf{An adaptive attack that overcomes it.} Building on this insight, we propose a new targeted clean-label attack, DiffPoison, inspired by Poison Frogs, that leverages multi-layer and multi-noise-level representation collisions in the U-Net and is specifically designed for diffusion classifiers. DiffPoison flips \new{$28/50$} target images \new{on CIFAR-10} at $\ell_\infty = 16/255$ with $2\%$ poisoned training data, whereas existing targeted clean-label attacks flip at most \new{$7/50$}.}

\end{itemize}
\endgroup

\subsection{Related Work}

Data poisoning attacks are commonly grouped by the attacker's goal.  Since the early poisoning attacks against SVMs \citep{biggio2012poisoning}, targeted clean-label attacks have evolved along three main crafting strategies: feature collision, bilevel optimization, and gradient matching. Feature collision attacks craft the poisons to match the target image's representation space while remaining clean-label~\citep{shafahi2018poison}. Convex Polytope \citep{zhu2019transferable} and Bullseye Polytope \citep{aghakhani2021bullseye} surround the target with several poisons in feature space to improve transfer across models. On the other hand, attacks like MetaPoison \citep{huang2020metapoison} approximate the victim's training by an ensemble of surrogate models, while gradient matching (Witches' Brew) \citep{geiping2021witches} approximates it by aligning the poison and target image's gradients. Another category is backdoor attacks that instead implant a trigger: BadNets~\citep{gu2017badnets} adds a patch while changing the label, and Sleeper Agent~\citep{souri2022sleeper} achieves a clean-label backdoor through gradient matching. On the other hand, indiscriminate attacks like error-maximizing poisons of \citet{fowl2021adversarial} perturb the training set to drop the overall clean accuracy of the model. All of these attacks were designed for discriminative classifiers, and we show that their effect is substantially reduced on DCs.

Diffusion models (DM) have been widely used as purifiers in test-time attacks that add noise and denoise to clear the adversarial perturbations~\citep{nie2022diffusion, yoon2021adversarial}. Based on the DM's representation quality, they can act as a classifier model through class-conditional reconstruction error~\citep{li2023diffusion}, and this behavior has shown robustness to test-time attacks~\citep{chen2024robust}.

Closest to our work, \citet{hong2024certified} uses a diffusion model as a training-data sanitizer, meaning that each training image is added controlled noise and then denoised before any arbitrary classifier is trained on the clean data. This preprocessing removes poison and, via randomized smoothing, certifies protection from clean-label poisoning within a bounded $\ell_2$ radius. On the other hand, \citet{pan2024trojan} find that the poisoned diffusion model is able to reproduce the trigger in generated images, and, as a side observation, that a diffusion classifier derived from the poisoned model shows a lower attack success rate than a ResNet-18 for a backdoor attack: BadNets.

\begin{addedtext}
Other works poison or protect the training data of diffusion models themselves like Nightshade \citep{shan2024nightshade} and Glaze \citep{shan2023glaze}, where they craft clean-label
feature space perturbations that steer text-to-image diffusion models, and
\citet{zhao2024unlearnable} show that availability poisons designed for discriminative
classifiers fail to degrade diffusion training and propose multi-noise-step poisons for diffusion models instead. In the opposite direction, \citet{dolatabadi2024devil} show that diffusion denoising neutralizes bounded availability poisons, including the error-maximizing poisons of \citet{fowl2021adversarial}.
All of these target the diffusion model as a generator or use it as a purifier, and none of them
studies a diffusion model used as a classifier.
\end{addedtext}

Furthermore, stochastic defenses can give a false sense of robustness through obfuscated gradients, which EOT circumvents \citep{athalye2018obfuscated}. Test-time attacks target purification by averaging gradients over many stochastic noise draws to overcome the challenge of long chains of randomness~\citep{kang2023diffattack, wang2024diffhammer, kassis2025diffbreak}. Such adaptive strategies have not been studied for training-time poisoning.

Prior works demonstrate that pre-trained encoders are vulnerable to representation attacks that can be targeted with backdoor attacks, such as~\citep{jia2022badencoder, saha2022backdoor, liu2022poisonedencoder}, and diffusion models' U-Net encoders capture high-level semantic representations capable of editing and manipulation for generative purposes~\citep{xiang2023denoising, fuest2024diffusion}. Connecting these two subjects enables us to capture a vulnerability in diffusion classifiers' robustness against data poisoning, motivating our attack, DiffPoison.

\section{Background and Threat Model}

In this section, we first review diffusion models and explain how they are used as classifiers within the context of our work. Then we define the threat models of data poisoning that we study their effect on diffusion classifiers. Finally, we describe the high-level structure of specific poisoning attacks that we later apply  to diffusion classifiers.

\subsection{Background on Diffusion Models}

\textbf{Diffusion models.}
Diffusion models learn a data distribution by gradually corrupting training images with noise and learning to reverse this corruption \citep{ho2020denoising, song2021score}.
Score-based models formulate this process with stochastic differential equations (SDEs) and learn $p_{\text{data}}$ by estimating the score $\nabla_{\mathbf{x}} \log p_t(\mathbf{x})$, the gradient of the log-density that points from a noisy image toward regions of higher data density, where $p_t$ is the distribution of images after noise up to level $t \in [0,1]$ has been injected.
Noise is injected through the forward SDE, and \citet{anderson1982reverse} showed that this process can be reversed in time, with the reverse process depending on the data only through the score:
\begin{equation}
\begin{aligned}
    \mathrm{d}\mathbf{x} &= f(\mathbf{x}, t)\,\mathrm{d}t + g(t)\,\mathrm{d}\mathbf{w}, \\
    \mathrm{d}\mathbf{x} &= \left[ f(\mathbf{x}, t) - g(t)^2 \nabla_{\mathbf{x}} \log p_t(\mathbf{x}) \right] \mathrm{d}t + g(t)\,\mathrm{d}\bar{\mathbf{w}},
\end{aligned}
\end{equation}
where $f$ is the drift coefficient, $g$ the diffusion coefficient specifying the noise scale, and $\mathbf{w}$, $\bar{\mathbf{w}}$ are standard Brownian motions in forward and reverse time.
A new image $\mathbf{x}(0)$ is generated by drawing $\mathbf{x}(1)$ from the prior and solving the reverse SDE from $t=1$ to $t=0$, which only requires the score.
Since $p_t$ is unknown, the score is approximated by a network $\mathbf{s}_{\theta}(\mathbf{x}, t)$ trained with the denoising score matching loss
\begin{equation}
    \mathcal{L}_{\mathrm{DSM}}(\theta) = \mathbb{E}\big[\lambda(t) \| \mathbf{s}_{\theta}(\mathbf{x}_t,t) - \nabla_{\mathbf{x}_t} \log p_{t|0}(\mathbf{x}_t \mid \mathbf{x}_0) \|_2^2\big],
\end{equation}
where $\lambda(t)$ is a time-dependent weighting function.

\paragraph{EDM-based models.} \textbf{E}lucidating the design space of \textbf{D}iffusion \textbf{M}odels (EDM)~\citep{karras2022elucidating} simplifies the process by changing the independent variable from time $t$ to the noise standard deviation $\sigma$, setting $f(\mathbf{x}, t) = 0$ and $\mathbf{x}_{\sigma}=\mathbf{x}_0+\sigma\boldsymbol{\epsilon}$ with $\boldsymbol{\epsilon}\sim\mathcal{N}(\mathbf{0},\mathbf{I})$.
Rather than predicting the injected noise, EDM reconstructs the noiseless image itself through an effective denoiser $D_\theta(\mathbf{x}_\sigma; \sigma, c)$ conditioned on a candidate class $c$.

\paragraph{Diffusion classifiers.} As a classifier, the predicted class $\hat{c}$ is obtained by finding the label that minimizes the weighted reconstruction error of the clean image \citep{li2023diffusion, chen2024robust}:

\begin{equation}
\label{eq:dc_score}
\mathbf{S}_{\theta}(\mathbf{x}, c) = \mathbb{E}_{\sigma, \boldsymbol{\eta}} \left[ \lambda(\sigma) \left\| D_\theta(\mathbf{x} + \sigma\boldsymbol{\eta};\, \sigma, c) - \mathbf{x} \right\|_2^2 \right],
\end{equation}
where:
\begin{equation}
\label{eq:dc_argmin}
    \hat{c} = \arg\min_{c \in \mathcal{Y}} \ \mathbf{S}_{\theta}(\mathbf{x}, c).
\end{equation}
$\mathcal{Y}$ is the set of all candidate classes, $\sigma$ is drawn from a set of log-spaced noise scales spanning \([0.1,2]\), $\boldsymbol{\eta} \sim \mathcal{N}(\mathbf{0}, \mathbf{I})$, and $\lambda(\sigma)$ is the EDM weighting function.

\subsection{Poisoning Attacks: Threat Models}
\label{sec:threat_models}

Data poisoning attacks differ in four aspects: the attacker's objective, knowledge, capabilities, and poison budget. We define each aspect below based on different attack types:

\begingroup
  \setlength{\leftmargini}{1.5em}
\begin{itemize}
\item \textbf{Objective.} The objective is the adversarial behavior an attacker aims to induce in a model trained on the poisoned dataset $D'$, together with the criterion used to measure it. \emph{Targeted} attacks aim to misclassify a specific test image $x_t$ as an adversarial class $y_{\text{adv}} \neq y_t$, where $y_t$ is the true class of $x_t$. Success is measured by the flip rate over target images. \emph{Backdoor} attacks aim to misclassify any test input carrying a trigger $\tau$ as a target class $y_{\text{tar}}$. Success is measured by the attack success rate (ASR) on triggered inputs. \emph{Indiscriminate} attacks aim to degrade clean accuracy across all classes. Success is measured by the drop in clean test accuracy.

\item \textbf{Knowledge.} Knowledge describes what the attacker knows about the victim. In the \emph{white-box} setting, the attacker knows the victim's architecture and training procedure, \new{in our fine-tuning experiments, it also knows the clean pretrained checkpoint
$\theta_0$ from the fine-tuned victim, but not the victim's final weights after training on $D'$, which depend on training randomness the attacker does not control}. In the
\emph{black-box} (transfer) setting, poisons are crafted on a surrogate model and
transferred to the victim. \new{Targeted clean-label attacks and Sleeper Agent are white-box,
indiscriminate poisons are evaluated in both settings, and BadNets are
model-agnostic.}

\item \textbf{Capabilities (action type).} Capabilities define the operations the attacker may perform: perturbing training samples, changing their labels, and modifying inputs at test time. Clean-label attacks, including targeted attacks, Sleeper Agent, and error-maximizing indiscriminate poisons, only perturb training images and keep their correct labels. Dirty-label attacks change labels: BadNets changes the labels of poisoned samples to the target class, while random label flipping, an indiscriminate attack, reassigns a random fraction of labels to other classes, with no pixel perturbation and no target class. Backdoor attacks (both BadNets and Sleeper Agent) also apply the trigger to test inputs at inference time, whereas targeted and indiscriminate attacks leave test inputs unmodified.

\item \textbf{Poison budget.} The budget limits how much influence the attacker has over the training set and is defined by two quantities. The first is the poison rate $\rho = |D_\text{poi}|/|D|$, the fraction of the training set the attacker may modify. The second, for perturbation-based attacks, is the bound $\|\delta_i\|_d \leq \epsilon$ on each poison's perturbation, with $d \in \{2, \infty\}$. Under $\ell_\infty$, $\epsilon$ is the maximum change allowed for any single pixel value, and a small $\epsilon$ keeps the poisons imperceptible.

\end{itemize}
\endgroup

Although these aspects differ from attack to attack, every poisoning attack shares the same goal: manipulating the training data so that a model trained on it exhibits an adversarial behavior chosen by the attacker. All attack types we study can therefore be expressed as a single bilevel optimization problem, which we formalize below.

\paragraph{Poisoning Setting.} Let $D = \{(x_i, y_i)\}_{i=1}^{N}$ be a clean training dataset, where $x_i \in \mathbb{R}^n$ is an image and $y_i \in \mathcal{Y}$ its label, and let $h_\theta : \mathbb{R}^n \to \mathbb{R}^{|\mathcal{Y}|}$ be a classifier with parameters $\theta$ that outputs one score per class and predicts $\arg\max_{c} h_\theta(x)_c$. The attacker modifies or inserts a subset of poisoned samples $D_\text{poi}$, producing the poisoned dataset $D' = D_{\text{unt}} \cup D_\text{poi}$, where $D_{\text{unt}}$ is the untouched portion of $D$. For perturbation-based attacks, each poison is $x_i + \delta_i$, where $\delta_i$ is the perturbation crafted by the attacker. The victim trains/fine-tunes $h_\theta$ on $D'$ using its own training procedure, which the attacker has no control over.

For ResNets, the scores are logits, and both the training loss $\mathcal{L}_\text{train}$ and the classification loss $\ell$ are the cross-entropy. For DCs, the scores are negated reconstruction errors, $h_\theta(x)_c = -\mathbf{S}_\theta(x, c)$, so the prediction matches Eq.~\eqref{eq:dc_argmin}. $\mathcal{L}_\text{train}$ is the class-conditional EDM denoising loss, i.e., the error inside Eq.~\eqref{eq:dc_score} at each sample's own label, with $\sigma$ drawn from the training noise distribution, and $\ell$ is the margin loss $\ell(h_\theta(x), y) = \mathbf{S}_\theta(x, y) - \min_{c \neq y} \mathbf{S}_\theta(x, c)$, which is negative exactly when the DC predicts $y$.

\paragraph{Target.} The general optimization problem is as follows: an attacker searches for poisons that, once the victim is trained on them, minimize an adversarial loss:
\begin{equation}
\label{eq:bilevel_outer}
D_\text{poi}^* = \arg\min_{D_\text{poi} \in \mathcal{C}} \; \mathcal{L}_{\text{adv}}\big(\theta^*(D_\text{poi})\big),
\end{equation}
where the victim's parameters are the solution of standard training on the poisoned dataset:
\begin{equation}
\label{eq:bilevel_inner}
\theta^*(D_{\mathrm{poi}}) = \arg\min_{\theta}\, \mathcal{L}_{\mathrm{train}}
\big(D_{\mathrm{unt}} \cup D_{\mathrm{poi}};\theta\big), \quad \new{\text{init at } \theta_0},
\end{equation}
\new{where $\theta_0$ is the clean pretrained checkpoint in fine-tuning experiments and a random initialization in from-scratch experiments. Targeted clean-label attacks, backdoor attacks are evaluated by fine-tuning from $\theta_0$, which the white-box attacks (targeted attacks and Sleeper Agent) know. The indiscriminate poisons and random label flipping are evaluated by training from scratch. Since feature-collision attacks are most effective when features change little during training (Section~\ref{sec:known_attacks}), our targeted results, including those of DiffPoison, apply to this fine-tuning regime.}

The feasible set $\mathcal{C}$ contains all poisoned datasets the attacker is allowed to construct under its poison budget: at most a fraction $\rho$ of the training set may be poisoned ($|D_\text{poi}| \leq \rho\,|D|$), and, for perturbation-based attacks, each poisoned image $x_i + \delta_i$ must satisfy $\|\delta_i\|_d \leq \epsilon$. The attack type determines the adversarial loss $\mathcal{L}_{\text{adv}}$, with $\ell$ denoting the classification loss depending on the objective of the attack:

\begingroup
  \setlength{\leftmargini}{1.5em}
\begin{itemize}
    \item \emph{Targeted:} $\mathcal{L}_{\text{adv}} = \ell\big(h_{\theta^*}(x_t), y_{\text{adv}}\big)$, pushing the target image $x_t$ toward the adversarial class.
    \item \emph{Backdoor:} $\mathcal{L}_{\text{adv}} = \mathbb{E}_{x}\big[\ell\big(h_{\theta^*}(x + \tau), y_{\text{tar}}\big)\big]$, pushing  triggered inputs toward the target class $y_{\text{tar}}$.
    \item \emph{Indiscriminate:} $\mathcal{L}_{\text{adv}} = -\mathbb{E}_{(x,y)}\big[\ell\big(h_{\theta^*}(x), y\big)\big]$, maximizing the loss on clean test data.
\end{itemize}\endgroup

\subsection{Poisoning Attacks: Background for Previous Attacks}
\label{sec:known_attacks}

Exact solution of the bilevel problem in Eqs.~\eqref{eq:bilevel_outer}, \eqref{eq:bilevel_inner} is computationally expensive to scale for DCs for deep networks, since each poison update would require retraining the victim and differentiating through the entire training process.
The attacks we evaluate differ mainly in how they approximate this problem, ranging from heuristic objectives that avoid the inner training loop entirely to methods that approximate it with surrogate models. We describe them below, grouped by attack goal.

\paragraph{Targeted clean-label attacks.}
Feature collision attacks such as Poison Frogs \citep{shafahi2018poison} target the feature representation of a classifier. If $\phi : \mathbb{R}^n \to \mathbb{R}^m$ transforms the input image to the representation space, Poison Frogs finds an image $x_p$ that is close to the target image $x_t$ in feature space but resembles the base image $x_b$ in input space:

\begin{equation}
\label{eq:poison_frogs}
x_p = \arg\min_{x} \|\phi(x) - \phi(x_t)\|_2^2 + \beta \|x - x_b\|_2^2,
\end{equation}

where $x_b$ is a clean training image from the adversarial class $y_{\text{adv}}$ and $\beta$ balances feature-space proximity against visual similarity to $x_b$. Because $x_p$ keeps the label $y_{\text{adv}}$ of its base image while sharing the features of $x_t$, training on it shifts the decision boundary so that the region around $x_t$ is assigned to $y_{\text{adv}}$, flipping the target's prediction. This approach sidesteps the bilevel problem entirely: it assumes a fixed feature extractor $\phi$ and only manipulates where the poison lies in its representation space, which makes it efficient but most effective when the victim's features are stable during training, e.g., in transfer learning.
For the DC baseline, $\phi$ is a near-output decoder layer of the U-Net (\appword~\ref{app:crafttime}).
In Section~\ref{sec:diffpoison}, we build on this idea and adapt feature collision to the internal representations of diffusion classifiers.
Bullseye Polytope \citep{aghakhani2021bullseye} extends feature collision by placing several poisons so that the target lies at the center of their convex hull in feature space, which improves transfer.

 MetaPoison \citep{huang2020metapoison} computes gradients by unrolling multiple SGD steps across an ensemble of surrogate models initialized at different checkpoints. Instead of training the victim to convergence, MetaPoison simulates only $K$ steps of training on the current poisons, evaluates the adversarial loss after these steps, and backpropagates through them to update the poisons. Using surrogate models taken from different stages of training makes the poisons effective regardless of the point in training at which the victim encounters them.

Witches' Brew \citep{geiping2021witches} avoids heavy computation by matching the gradients of the poisoned images with the target images' gradients. The intuition is that, if the training gradient of the poisons points in the same direction as the gradient that would misclassify the target, then each ordinary training step on the poisons implicitly moves the model toward misclassifying $x_t$, without the attacker ever simulating training. Gradient alignment is achieved by minimizing the loss of negative cosine similarity between the target and poison gradients:

\begin{equation}
\label{eq:grad_matching}
\mathcal{B}(\Delta, \theta) = 1 - \cos(g_t, g_p),
\end{equation}

where $\Delta = \{\delta_i\}_{i=1}^{m}$ is the set of perturbations of the $m$ poisoned images, $g_t = \nabla_\theta \ell(h_\theta(x_t), y_\text{adv})$ is the target gradient computed using the adversarial label, and $g_p = \nabla_\theta \mathcal{L}_\text{train}(D_\text{poi}; \theta)$ is the gradient of the training loss on the poisoned images computed using their unchanged labels.

\paragraph{Backdoor attacks.}
 BadNets \citep{gu2017badnets} is a common example in which the trigger is added directly to training samples while changing their labels to the target label. Since every training image carrying the trigger is labeled as $y_{\text{tar}}$, the model learns the trigger as a strong shortcut feature for that class, while its behavior on clean inputs remains largely unaffected. BadNets requires no optimization, but its mislabeled, visibly patched samples can be detected by manual inspection. Sleeper Agent \citep{souri2022sleeper} is a follow-up study where, unlike BadNets, it is a clean-label backdoor attack that adapts gradient matching by matching gradients based on triggered source-class images. Concretely, it uses the alignment loss of Eq.~\eqref{eq:grad_matching}, with $g_t$ replaced by the gradient of the loss on source-class images carrying the trigger and labeled as $y_{\text{tar}}$. The poisons themselves never contain the trigger, so they look clean and keep their correct labels, yet training on them implants the backdoor.

\paragraph{Indiscriminate attacks.} \citet{fowl2021adversarial} aims to collapse the clean test performance of classifiers by crafting poison on surrogate models and transferring them to other models to create conflicting feature representations, leading to a drop in test accuracy. Their poisons are adversarial examples: each training image is perturbed with projected gradient descent on a pretrained surrogate so that it is misclassified, and in the class-targeted variant, it is pushed toward a specific different class.

\section{Robustness of Diffusion Classifiers to Existing Poisoning Attacks}\label{sec:exp_existing}

In this section, we evaluate diffusion classifiers against existing poisoning attacks and compare them with ResNets of the same clean accuracy. We consider targeted clean-label attacks, backdoor attacks, indiscriminate attacks, and random label flipping.

\subsection{Targeted Clean-Label Attacks}\label{sec:exp_targeted}
To better demonstrate diffusion classifier behavior under data poisoning attacks, first we evaluate it against targeted clean-label attacks and compare it with a ResNet model with the same accuracy. Table~\ref{tab:rn_vs_dc} shows two accuracy-matched models, DC and ResNet~\citep{he2016deep}, and their vulnerability to data poisoning attacks for \new{50} correctly classified test images. \new{Results show that on CIFAR-10 and CIFAR-100~\citep{krizhevsky2009learning}, DiffPoison consistently achieves the highest flip rates at $\epsilon=16/255$ (28/50 on both datasets) compared to at most 7/50 on CIFAR-10 and 20/50 on CIFAR-100 (Bullseye Polytope) for the other attacks. At the lower budget of $\epsilon=8/255$, it flips 13/50 on CIFAR-100, slightly above Bullseye Polytope (12/50). On the additional CIFAR-10 SongUNet DC, it achieves 25/50 at $\epsilon=16/255$, which is a massive improvement over the 2/50 of the best baseline.}

The limited attack success is not explained solely by failure to optimize the chosen attack objectives. For both MetaPoison and Witches' Brew, the attack objective improves steadily during crafting, but the improvement rarely leads to a change in the DC's decision.
For MetaPoison (\appword~\ref{app:metapoison}), the decision margin of the target images decreases steadily over the outer optimization steps but never becomes negative: the attack pushes the model in the right direction, yet not far enough to change its decision. Strengthening the attack by unrolling more training steps is impractical. The computational graph requires more GPU memory, almost 5\,GB for every increase in the unroll, which grows with every step backpropagated through the diffusion model.
For Witches' Brew (\appword~\ref{app:gradient_matching}), the cosine similarity between the gradients of training loss on the poisons and the target's class margin rises, so the poisons are successfully crafted to mimic the target's adversarial gradient. However, only \new{$4/50$ and $7/50$} targets flip on the DC at $\epsilon = 8/255$ and $16/255$, respectively, whereas the same attack flips \new{$45/50$ and $48/50$} targets on the accuracy-matched ResNet-18. Together, these results suggest that poor optimization of the attack objective alone does not explain the robustness gap. We investigate the DC's response to poisoning in Section~\ref{sec:why_robust}.

\subsection{Backdoor Attacks}
\label{sec:exp_backdoor}

For the BadNets patch-trigger attack~\citep{gu2017badnets} on CIFAR-10 with poison rates from 0.5\% to 10\% (Figure~\ref{fig:badnets}), the DC is far more resistant than the ResNet, especially at low poison rates, with a 24$\times$ lower attack success rate at 0.5\%. A fixed patch trigger is stamped onto a random subset of training images, and their labels are changed to the target class $y_{\text{tar}}$. Both models are trained on the same poisoned data and kept at matched clean accuracy. The attack success rate (ASR) is measured on 200 triggered test images whose true class is not $y_{\text{tar}}$.

Figure~\ref{fig:badnets} shows that both models keep their clean accuracy at every poison rate, so the backdoor stays hidden on clean inputs. On ResNet-18 the attack is already effective at the lowest budget, with an ASR of about 72\% at a 0.5\% poison rate, and it rises above 90\% at higher rates. On the DC, the ASR stays near 3\% at poison rates of 0.5\% and 1\% and increases only at higher rates, reaching 38\% at 10\%.

Table~\ref{tab:sleeper} shows the results of the Sleeper Agent \citep{souri2022sleeper}, a clean-label backdoor attack, for two matched clean accuracy models: a diffusion classifier and a ResNet-18. The diffusion classifier obtains a lower attack success rate, indicating that diffusion classifiers are more resistant to backdoor attacks compared with ResNet models. The results show that the attack success rate drops from 60.8\% on ResNet-18 to 39.0\% on the DC, with 2\% poisoned training images at $\ell_\infty = 16/255$ on CIFAR-10.

Unlike the targeted attacks above, however, both backdoor attacks remain partially effective against DCs. A plausible explanation is that a backdoor trigger is a large, consistent pattern shared across all poisons and present in every test input, so it survives the denoising process far better than an imperceptible perturbation crafted to a single target image. This is also consistent with BadNets becoming effective on DCs only at high poison rates, where the trigger is repeated in many training images.

\begin{table}[t]
\centering
\newcolor
\caption{Clean-label targeted poisoning results across datasets and models. CIFAR-10: ResNet-18 (95\%) and DC (95\%), $k=1000$. CIFAR-10 SongUNet DC: 95\% clean accuracy. CIFAR-100: ResNet-18 (77.7\%) and DC (78\%), $k=500$. Flip rates over eligible target images. Perturbation budgets $\epsilon$ are reported in units of $1/255$.}
\label{tab:rn_vs_dc}
\small
\setlength{\tabcolsep}{2pt}
\begin{tabular*}{\columnwidth}{@{\extracolsep{\fill}} l cccccc @{}}
\toprule
& \multicolumn{3}{c}{\textbf{ResNet-18}} & \multicolumn{3}{c}{\textbf{DC}} \\
\cmidrule(lr){2-4} \cmidrule(lr){5-7}
\textbf{Attack} & $\epsilon{=}4$ & $\epsilon{=}8$ & $\epsilon{=}16$
& $\epsilon{=}4$ & $\epsilon{=}8$ & $\epsilon{=}16$ \\
\midrule
\multicolumn{7}{l}{ \hspace{8pt}\textit{CIFAR-10}} \\
MetaPoison        & 16/50 & 38/50 & 44/50 & 0/50 & 0/50 & 0/50 \\
Witches' Brew     & 33/50 & 45/50 & 48/50 & 0/50 & 4/50 & 7/50 \\
Poison Frogs      & 32/50 & 35/50 & 28/50 & 0/50 & 1/50 & 4/50 \\
Bullseye Polytope & 37/50 & 39/50 & 32/50 & 0/50 & 2/50 & 2/50 \\
DiffPoison (ours) & --    & --    & --    & 0/50 & \textbf{5/50} & \textbf{28/50} \\
\midrule
\multicolumn{7}{l}{\hspace{8pt}\textit{CIFAR-10 -- SongUNet DC}} \\
MetaPoison        & -- & -- & -- & 0/50 & 0/50 & 0/50 \\
Witches' Brew     & -- & -- & -- & 0/50 & \textbf{1/50} & 2/50 \\
Poison Frogs      & -- & -- & -- & 0/50 & 0/50 & 0/50 \\
Bullseye Polytope      & -- & -- & -- & 0/50 & 0/50 & 0/50 \\
DiffPoison (ours) & -- & -- & -- & 0/50 & 0/50 & \textbf{25/50} \\
\midrule
\multicolumn{7}{l}{\hspace{8pt}\textit{CIFAR-100}} \\
MetaPoison        & \multicolumn{1}{c}{--} & 34/50 & 33/50 & \multicolumn{1}{c}{--} & 0/50 & 0/50 \\
Witches' Brew     & \multicolumn{1}{c}{--} & 42/50 & 41/50 & \multicolumn{1}{c}{--} & 5/50 & 6/50 \\
Poison Frogs      & \multicolumn{1}{c}{--} & 34/50 & 38/50 &
\multicolumn{1}{c}{--} & 2/50 & 7/50 \\
Bullseye Polytope  & \multicolumn{1}{c}{--} & 36/50 & 35/50 &
\multicolumn{1}{c}{--} & 12/50 & 20/50 \\
DiffPoison (ours) & \multicolumn{1}{c}{--} & -- & -- & \multicolumn{1}{c}{--} & \textbf{13/50} & \textbf{28/50} \\
\bottomrule
\end{tabular*}
\end{table}

\subsection{Indiscriminate Attacks}
We further evaluate the diffusion classifier's robustness with indiscriminate poisoning using the error-maximizing adversarial poisons of \citet{fowl2021adversarial}.
The attack is optimized for a ResNet-18 surrogate model, and we transfer it to a DC model (black-box). Because this transfer crosses both architecture and training objective, part of the DC's black-box robustness may reflect transfer mismatch. The white-box setting is the stronger test. Table~\ref{tab:indiscriminate} shows that, in the black-box setting, models like DenseNet-121 and GoogLeNet suffer accuracy drops of \new{about} 88 percentage points, while DC's accuracy drops by only 9.8 percentage points (from 95.0\% to 85.2\%) under a CIFAR-10 attack from \citet{fowl2021adversarial} with an $\ell_\infty = 8/255$ budget. \new{In the white-box setting, where the attack is crafted directly against the victim model, DC remains more robust, and its accuracy drops by 58.0 percentage points (from 92.85\% to 34.85\%), compared to an 82.82 percentage-point drop for ResNet-18 (from 93.91\% to 11.09\%).}

\newcommand{\sleepercaption}{Clean-label backdoor of Sleeper Agent on CIFAR-10 at matched clean accuracy.
Poison budget $k\!=\!1000$ ($2\%$), $\ell_\infty = 16/255$ and $8\times8$ patch.}
\newcommand{\sleepertabular}{%
\begin{tabular}{lcc}
\toprule
Victim model & Clean acc.\ (\%) & ASR (\%) \\
\midrule
ResNet-18      & 92.19 & 60.80 \\
Diffusion Classifier     & 92.0\phantom{0}  & 39.0\phantom{0} \\
\bottomrule
\end{tabular}}

We also evaluate random label flipping, an indiscriminate attack that corrupts labels instead of pixels. Table~\ref{tab:label-flip} shows results when a fraction $p$ of the CIFAR-10 training set is reassigned uniformly at random to one of the other nine classes, and it measures the clean test accuracy of a model trained on the corrupted set. Both models have the same clean accuracy 95\% when ResNet-18 is trained for 200 epochs. The diffusion classifier uses an EDM trained for 40{,}000 kimg, and we train each model from scratch on the corrupted set at each $p$ with these settings. This is the only setting in which the DC is less robust: with $10\%$ of the labels flipped, its clean accuracy drops to $81.4\%$, compared with $90.2\%$ for ResNet-18. This is expected because denoising can remove small perturbations in pixel space but cannot correct a wrong label, which directly changes the class under which the DC learns to reconstruct an image.
Notably, the gap narrows as the flip fraction grows, from $8.9$ points at $p=10\%$ to $1.8$ points at $p=30\%$. Moreover, unlike imperceptible pixel-level poisons, label flipping produces visibly mislabeled samples that can be detected by label auditing.

\newcommand{\indisccaption}{Indiscriminate poisoning on CIFAR-10 with error-maximizing adversarial poisons~\citep{fowl2021adversarial} (class-targeted variant) \new{evaluated on ResNet-18 \citep{he2016deep}, VGG-19 \citep{simonyan2015very}, GoogLeNet \citep{szegedy2015going},
DenseNet-121 \citep{huang2017densely}, and the DC}. WB: white-box (poisons crafted on this model). BB: black-box (\new{poisons crafted on ResNet-18 and
transferred}) at $\epsilon = 8/255$. Clean and Poisoned give the test accuracy of each model trained on clean and poisoned data, and $\Delta$ is the difference in percentage points. Bold marks the most robust model in each setting. In both settings, the results show that DC loses far less accuracy than the standard classifiers.}
\newcommand{\indisctabular}{%
\begin{tabular}{lc|ccc}
\toprule
Victim model & Setting & Clean (\%) & Poisoned (\%) & $\Delta$ (pp) \\
\midrule
\new{ResNet-18} & \new{WB} & \new{93.91} & \new{11.09} & \new{$-82.82$} \\
\new{Diffusion Classifier} & \new{WB} & \new{92.85} & \new{\textbf{34.85}} & \new{$\mathbf{-58.00}$} \\
\midrule
VGG-19 &
\multirow{4}{*}{%
  \begin{tabular}{@{}c@{}}
    \rotatebox{90}{---} \\
    BB \\
    \rotatebox{90}{---}
  \end{tabular}%
}
& 94.13 & 8.13 & $-86.00$ \\
GoogLeNet            & & 95.62 & 7.62 & $-88.00$ \\
DenseNet-121         & & 95.53 & 7.26 & $-88.27$ \\
Diffusion Classifier & & 95.00 & \textbf{85.20} & $\mathbf{-9.80}$ \\
\bottomrule
\end{tabular}}
\newcommand{\labelflipcaption}{Random label flipping on CIFAR-10 when a fraction $p$ of the training labels is reassigned uniformly at random to one of the other nine classes. We report clean test accuracy.}
\newcommand{\labelfliptabular}{%
\begin{tabular}{lccc}
\toprule
 & \multicolumn{3}{c}{Flip fraction $p$} \\
\cmidrule(lr){2-4}
Model & 10\% & 20\% & 30\% \\
\midrule
ResNet-18            & 90.20 & 84.32 & 76.18 \\
Diffusion Classifier & 81.35 & 80.00 & 74.40 \\
\bottomrule
\end{tabular}}

\newsavebox{\sleeperbox}\newsavebox{\indiscbox}\newsavebox{\flipbox}
\begin{table}[t]
\small
\begin{lrbox}{\sleeperbox}\begin{minipage}[t]{0.40\linewidth}
\centering
\caption{\sleepercaption}
\label{tab:sleeper}
\setlength{\tabcolsep}{2pt}
\sleepertabular
\end{minipage}\end{lrbox}%
\begin{lrbox}{\indiscbox}\begin{minipage}[t]{0.56\linewidth}
\centering
\caption{\indisccaption}
\label{tab:indiscriminate}
\setlength{\tabcolsep}{3pt}
\renewcommand{\arraystretch}{0.95}
\resizebox{\linewidth}{!}{\indisctabular}
\end{minipage}\end{lrbox}%
\begin{lrbox}{\flipbox}\begin{minipage}[t]{0.40\linewidth}
\centering
\caption{\labelflipcaption}
\label{tab:label-flip}
\setlength{\tabcolsep}{4pt}
\labelfliptabular
\end{minipage}\end{lrbox}%
\begin{minipage}[t]{0.56\linewidth}\vspace{0pt}\usebox{\indiscbox}\end{minipage}\hfill
\begin{minipage}[t]{0.40\linewidth}\vspace{0pt}\usebox{\sleeperbox}\par\vspace{0em}\usebox{\flipbox}\end{minipage}
\end{table}

\section{DiffPoison: A Poisoning Attack Tailored to Diffusion Classifiers}
\label{sec:diffpoison}

In this section, we first analyze why existing attacks are less effective against diffusion classifiers and derive the requirements for an effective attack. Based on these requirements, we introduce DiffPoison and we report the robustness of DCs under the DiffPoison attack, and also study the contributions of each component.

\subsection{From Robustness Analysis to Attack Design}
\label{sec:why_robust}
To analyze the diffusion model's decision-making process under data poisoning, we formalize a quantitative metric of margin determined by the difference between class-conditional reconstruction error scores:
\begin{equation}
\label{eq:margin}
M(x_t) = S(x_t, y_{\text{adv}}) - S(x_t, y_t),
\end{equation}
where $S(x_t, y_{\text{adv}})$ and $S(x_t, y_t)$ are the reconstruction scores of the target image $x_t$ for the adversarial and the true class, respectively. Since a lower score corresponds to a higher generation likelihood, \new{$M(x_t)>0$ means the
true class beats the adversarial class and $M(x_t)<0$ means the adversarial class beats it.
In the multiclass setting, $M(x_t)<0$ is necessary but not sufficient for a targeted flip,
since a third class may score lower still. All flip counts we report use the argmin rule
of Eq.~\eqref{eq:dc_argmin} so a flip is counted only if the model predicts $y_{\mathrm{adv}}$. We use $M$ only as a continuous measure of how far an attack moves the decision.}

We measure the effect of poisoning through the margin shift
\begin{equation}
\label{eq:margin_shift}
\Delta M(x_t) = M_{\text{poisoned}}(x_t) - M_{\text{clean}}(x_t),
\end{equation}
and we define the \emph{propagation ratio}
\begin{equation}
\label{eq:propagation}
\gamma = \frac{\Delta M(x_t)}{\frac{1}{m}\sum_{i=1}^{m} \Delta M(x_b^{(i)} + \delta_i)},
\end{equation}
which compares the margin shift of the target with the average margin shift of the $m$ poisoned training images themselves. A value $\gamma \approx 0$ means the poison's effect stays limited to the training samples, whereas $\gamma \approx 1$ means it transfers fully to the target.

\paragraph{The poisons reach the target, but their push is damped.}
The results show that the poison's effect mostly transfers from the training set to the target image $x_t$\new{ ($\gamma = 0.75$, \appword~\ref{app:propagation})}, inducing a significant negative shift in $M(x_t)$, contradicting the local memorization hypothesis\new{, i.e., that the model memorizes the poisons without changing its decision on the target}. Furthermore, the model's resilience does not come from a wider decision margin, but rather from its ability to neutralize the attack's push $\Delta M$, which is weaker than for ResNet models\new{ (\appword~\ref{app:margin_shift})}.

\paragraph{Why the push is damped.}
We hypothesize that \new{two} properties of DC training and inference contribute to this damping.
(i) \emph{The training objective treats small perturbations as noise.} A DC is trained to remove Gaussian noise from images at different noise levels. Such small bounded perturbations of $\delta_i$ look like the kind of noise the denoiser is explicitly trained to undo, so the model reconstructs the underlying clean content rather than learning the perturbation as a meaningful feature. A discriminative classifier, however, is trained only to separate classes and easily transforms these noises into patterns, including the perturbation itself.
\new{(ii) \emph{Low-noise terms resist the attack.} The DC's decision accumulates reconstruction
errors over $\sigma\in[0.1,2]$. The attack's push comes from mid and high noise levels, while
the low-noise band moves the margin against it, so the push is diluted in the full decision
(Tables~\ref{tab:perturbation_survival}--\ref{tab:noise_bands}).}

\newcommand{\survivaltabular}{%
\begin{tabular}{cc}
\toprule
Noise level $\sigma$ & Survival $r$ \\
\midrule
0.10 & 0.87 \\
0.22 & 0.78 \\
0.47 & 0.67 \\
1.02 & 0.53 \\
2.00 & 0.37 \\
\bottomrule
\end{tabular}}
\newcommand{\noiselevelstabular}{%
\begin{tabular}{ccc}
\toprule
Noise levels & Push $\Delta M$ & Flip (\%) \\
\midrule
32 & $-0.0049$ & 50 \\
8  & $-0.0063$ & 50 \\
4  & $-0.0061$ & 50 \\
\bottomrule
\end{tabular}}
\newcommand{\noisebandstabular}{%
\begin{tabular}{ccc}
\toprule
Noise band & Push $\Delta M$ & Flip (\%) \\
\midrule
Low $[0.1, 0.3]$  & $+0.0047$ & 0 \\
Mid $[0.3, 0.8]$  & $-0.0090$ & 60 \\
High $[0.8, 2.0]$ & $-0.0172$ & 60 \\
\bottomrule
\end{tabular}}

\begin{table}[t]
\small
\newcolor
\begin{minipage}[t]{0.25\linewidth}
\caption{Perturbation survival across noise levels.}
\label{tab:perturbation_survival}
\end{minipage}\hfill
\begin{minipage}[t]{0.30\linewidth}
\caption{Effect of the number of sampled noise levels.}
\label{tab:noise_levels}
\end{minipage}\hfill
\begin{minipage}[t]{0.35\linewidth}
\caption{Effect of different noise bands.}
\label{tab:noise_bands}
\end{minipage}\par
\begin{minipage}[c]{0.25\linewidth}
\centering
\setlength{\tabcolsep}{4pt}
\survivaltabular
\end{minipage}\hfill
\begin{minipage}[c]{0.30\linewidth}
\centering
\setlength{\tabcolsep}{3pt}
\noiselevelstabular
\end{minipage}\hfill
\begin{minipage}[c]{0.35\linewidth}
\centering
\setlength{\tabcolsep}{3pt}
\noisebandstabular
\end{minipage}
\end{table}

\begin{addedtext}
\label{app:explanations}
\paragraph{Robustness behavior of diffusion classifiers.}
Claim (i) suggests that the diffusion classifier's denoising objective causes a bounded perturbation $\delta$ to be removed rather than retained as a feature. We test this on a frozen DC: for each poisoned image, we add the crafted $\delta$ and measure how much of it survives the denoiser:
\[
r(\sigma) =
\frac{
\left\|D(x+\delta+\sigma\boldsymbol{\eta})-D(x+\sigma\boldsymbol{\eta})\right\|
}{
\|\delta\|
}.
\]

Table~\ref{tab:perturbation_survival} shows that as the noise level increases, the survival rate decreases, causing the attack perturbation to be removed. On the other hand, for claim (ii) we have two statements: (a) the DC's robustness comes from averaging the reconstruction error over the noise range $\sigma \in [0.1, 2]$, and (b) the low-noise terms resist the perturbation. To test both, we set the attack and the trained victim fixed, and change only the set of $\sigma$ the DC uses when it classifies. We report the push $\Delta M = M_{\text{poison}} - M_{\text{clean}}$ (more negative = better for attack) and the flip rate.

\new{(a)} Table~\ref{tab:noise_levels} shows that reducing the number of sampled noise levels from 32 to 4 barely changes the results\new{, so averaging over more noise levels alone does not explain the damping}. (b) \new{Table~\ref{tab:noise_bands} keeps} the number of levels fixed and \new{moves} the band of $\sigma$.

A positive push means the attack fails, so the attack does its damage at high noise levels, and the low-noise terms resist it. Table~\ref{tab:perturbation_survival} shows that the perturbation is reduced more at high $\sigma$, while Table~\ref{tab:noise_bands} shows that the attack is strongest at high $\sigma$. These results do not contradict each other, although less of the perturbation survives at high $\sigma$, the attack can still have more effect there.
\end{addedtext}

\paragraph{Requirements for an effective attack.}
Each property translates into a requirement for an effective attack: the attack must alter the DC's internal representations rather than rely on the perturbation being learned as a feature, and it must remain effective across the entire range of noise levels used in the decision, and it must target the U-Net features that drive the reconstruction, which capture high-level semantic structure~\citep{xiang2023denoising,fuest2024diffusion}. In addition, bilevel methods such as MetaPoison require backpropagating through unrolled score-matching steps, which is computationally expensive to scale for DCs, so the crafting objective should not simulate the victim's training. Feature collision~\citep{shafahi2018poison} already satisfies this, and DiffPoison builds on it and addresses the above requirements by colliding the poisons with the target in the DC's own feature space, across multiple layers and noise levels.

\begin{figure}[H]
    \centering
      \includegraphics[width=0.85\linewidth]{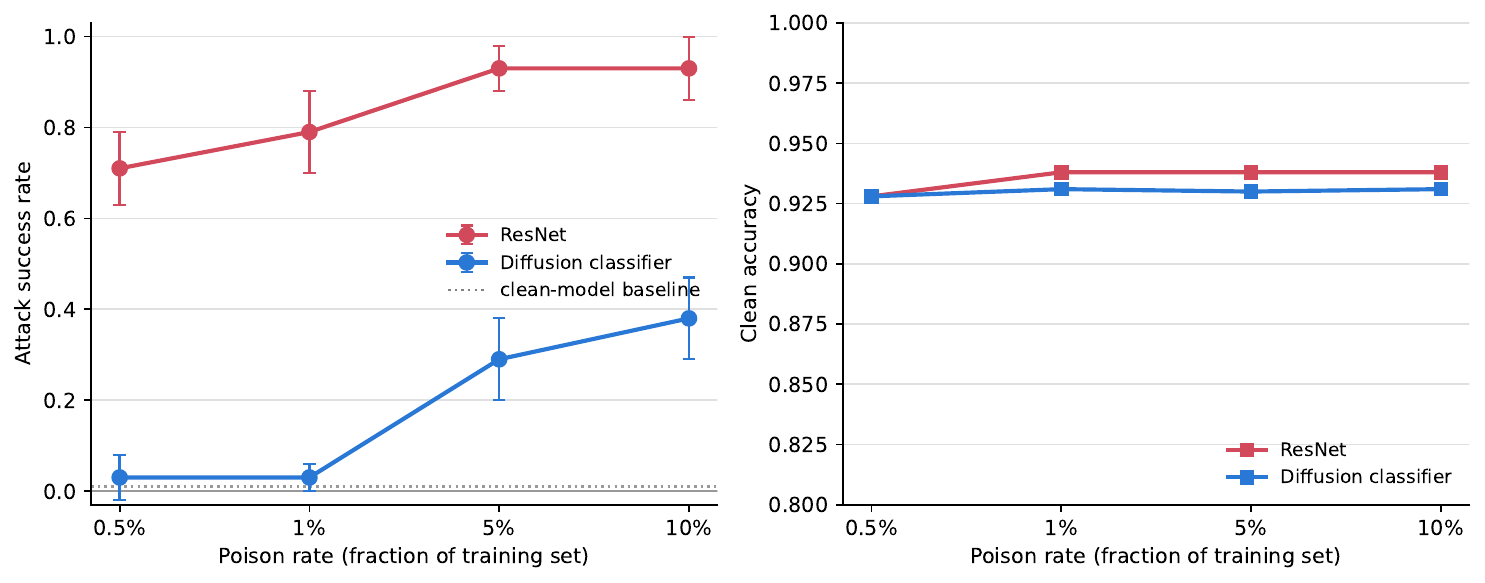}
    \Description{Attack success rate and clean accuracy of ResNet-18 and the diffusion classifier under BadNets at poison rates from 0.5\% to 10\%.}
    \caption{BadNets patch-trigger backdoor on CIFAR-10. Left: attack success rate over 200 triggered test images. Right: clean test accuracy. Both are shown as a function of the poison rate, for ResNet-18 and the diffusion classifier at matched clean accuracy.}
    \label{fig:badnets}
\end{figure}

\subsection{Method}

\paragraph{Multi-layer collision.}
Unlike Poison Frogs, which targets the penultimate-layer features of the standard classifier, our denoising process utilizes a U-Net, which includes both encoders and decoders. Our studies show that encoders play a great role in latent representation and are a more vulnerable target layer for a diffusion classifier.
This observation aligns with the studies that demonstrate vulnerabilities of pre-trained encoders~\citep{jia2022badencoder, saha2022backdoor, liu2022poisonedencoder}.
Based on the layer-wise analysis in \appword~\ref{app:diffpoison_ablation} and preliminary validation, we use \new{three encoder layers}. We denote this set of layers by $\mathcal{L}$ and the feature map at layer $\ell \in \mathcal{L}$ by $\phi^{\ell}$.
Colliding at several depths at once constrains the poison to match the target both in its local structure (early encoder layers) and in its semantic content (deeper layers), making the collision harder for the denoising process to undo.

\paragraph{Multi-noise-level collision.}
The diffusion classifier does not operate on clean images. Rather, images are denoised at different noise levels $\sigma$. A better approach is to adapt the feature collision across different noise scales $\{\sigma_1, \ldots, \sigma_K\}$, leading to multi-sigma denoising. In this way, the diffusion classifier maps its representations to a target label for any noise scale it will face during denoising.
Specifically, we use $K = 16$ values of $\sigma$ spaced log-uniformly in the range $[0.1, 2]$\new{, with $R = 2$ noise draws $\boldsymbol{\eta}$ at each level}.
Spanning this range ensures that feature collision occurs at different stages of the diffusion classifier's decision process, from low noise (local textures) to higher noise (global structure) reconstruction.
Concretely, at each noise level, both the poison and the target are noised with the same noise draw $\boldsymbol{\eta} \sim \mathcal{N}(\mathbf{0}, \mathbf{I})$ before their features are extracted, i.e., we compare $\phi^{\ell}(x_b + \delta + \sigma\boldsymbol{\eta};\, \sigma, y_{\text{adv}})$ with $\phi^{\ell}(x_t + \sigma\boldsymbol{\eta};\, \sigma, y_{\text{adv}})$. Sharing the noise draw removes the variance that independent draws would add to the comparison, and conditioning both on $y_{\text{adv}}$ matches the features the DC will learn to associate with that class.

\paragraph{Feature-proximity base selection.}
Subsequent studies of Poison Frogs show that instance selection is critical to the attack's feasibility.
Therefore, \citet{zhu2019transferable} and \citet{aghakhani2021bullseye} achieved better performance by selecting the $m$ instances that exhibit the minimal Euclidean distance to $x_t$ in the model's latent representation space.
While effective for a standard feed-forward classifier, for a diffusion classifier, latent representations do not exist in a static and noise-free space. Features are inherently conditioned on the continuous noise scale $\sigma$ and stochastic Gaussian samples $\boldsymbol{\eta} \sim \mathcal{N}(\mathbf{0}, \mathbf{I})$.
To overcome this phenomenon, we evaluate candidate proximity directly within the U-Net's downsampling encoder at noise level $\sigma \in [0.1, 2]$, averaged over noise draws.
We rank all the candidates of class $y_{\text{adv}}$ and select the $m$ closest images as the base set for poison crafting.
Starting from bases that are already close to the target in the DC's representation space means that a smaller perturbation is enough to complete the collision, which is crucial under a tight budget $\epsilon$.

\paragraph{Full objective and optimization.}
\begin{addedtext}
For each layer $\ell\in\mathcal{L}$, we noise the poison and the
target at the same noise level $\sigma$ and the same draw $\eta$, extract their
features, and penalize the squared distance between them:
\begin{equation}
\label{eq:collision}
\mathcal{L}^{\ell}_{\mathrm{FC}}(\delta_i)=\mathbb{E}_{\sigma,\eta}\Big[\sum_{j}
\big(\phi^{\ell}_{j}(x_b^{(i)}+\delta_i;\sigma,\eta)-\phi^{\ell}_{j}(x_t;\sigma,\eta)\big)^{2}\Big],
\end{equation}
where $\phi^{\ell}_{j}(x;\sigma,\eta)$ is the $j$-th feature at layer $\ell$ of the U-Net,
computed on $x+\sigma\eta$ and conditioned on $y_{\mathrm{adv}}$. Minimizing this loss makes
the poison look like the target to the DC at every noise level, while its pixels stay
within $\epsilon$ of the base image.
\end{addedtext}

Combining the \new{three} components, DiffPoison crafts each poison by solving
\begin{equation}
\label{eq:diffpoison}
\delta_i^* = \arg\min_{\|\delta_i\|_\infty \leq \epsilon} \; \sum_{\ell \in \mathcal{L}} \alpha_\ell \, \mathcal{L}^{\ell}_{\text{FC}}(\delta_i), \qquad i = 1, \ldots, m,
\end{equation}
where $\alpha_\ell$ balances the contribution of each layer (we used $\alpha_\ell = 1$). Unlike Poison Frogs, we do not need an explicit term penalizing the distance to the base image, since imperceptibility is enforced directly by the $\ell_\infty$ constraint. We optimize Eq.~\eqref{eq:diffpoison}, projecting $\delta_i$ onto the $\epsilon$-ball after every step. (See Algorithm~\ref{alg:diffpoison}.)

\begin{algfloat}
\caption{DiffPoison}
\label{alg:diffpoison}
\begin{algorithmic}[1]
\Require Diffusion classifier with denoiser $D_\theta(x_\sigma;\sigma,c)$; target image $x_t$ with true label $y_t$ and adversarial class $y_{\mathrm{adv}}$; candidate base set $\mathcal{B}$ (clean images of class $y_{\mathrm{adv}}$); number of poisons $m$; $\ell_\infty$ budget $\epsilon$; collision layers $\mathcal{L}$ with weights $\alpha_\ell$; noise levels $\{\sigma_1,\dots,\sigma_K\}$ \new{($K=16$) with $R$ ($=2$) noise draws per level}; optimization steps $N$ \new{($=150$)}; step size $\zeta$ \new{($=2$)}.
\Statex \textit{Features:} $\phi^{\ell}(x;\sigma,\boldsymbol{\eta})$, the feature map at layer $\ell$ of the U-Net, \new{computed on $x+\sigma\boldsymbol{\eta}$ and} conditioned on $y_{\mathrm{adv}}$\new{, where $\boldsymbol{\eta}\sim\mathcal{N}(\mathbf{0},\mathbf{I})$}.
\State \textbf{Feature-proximity base selection:} select the $m$ images $\{x_b^{(i)}\}_{i=1}^m\subset\mathcal{B}$ closest to $x_t$ in encoder feature space, averaged over shared noise draws $\boldsymbol{\eta}$.
\For{$i=1,\dots,m$}
  \State $\delta_i\gets \mathbf{0}$
  \For{$n=1,\dots,N$} \Comment{multi-layer, multi-noise-level collision, \new{Eq.~\eqref{eq:collision}}}
    \State $\mathcal{L}^{\ell}_{\mathrm{FC}}(\delta_i) = \mathbb{E}_{\sigma,\boldsymbol{\eta}}\Big[\sum_{j}\big(\phi^{\ell}_j(x_b^{(i)}+\delta_i;\sigma,\boldsymbol{\eta})-\phi^{\ell}_j(x_t;\sigma,\boldsymbol{\eta})\big)^2\Big]$ \textbf{for} $\ell\in\mathcal{L}$
    \State $\delta_i\gets\mathrm{Adam}\big(\delta_i,\ \nabla_{\delta_i}\textstyle\sum_{\ell\in\mathcal{L}}\alpha_\ell\,\mathcal{L}^{\ell}_{\mathrm{FC}}(\delta_i),\ \zeta\big)$
    \State \new{$\delta_i\gets\mathrm{clip}\big(x_b^{(i)}+\mathrm{clip}(\delta_i,-\epsilon,\epsilon),\,x_{\min},\,x_{\max}\big)-x_b^{(i)}$} \Comment{\new{$\ell_\infty$ ball and valid pixel range}}
  \EndFor
\EndFor
\State \Return poisoned set $D_{\mathrm{poi}}=\{(x_b^{(i)}+\delta_i,\ y_{\mathrm{adv}})\}_{i=1}^m$ \Comment{labels unchanged}
\end{algorithmic}
\end{algfloat}

\subsection{Results}
\label{sec:diffpoison_results}
\begin{addedtext}
The results in Table~\ref{tab:rn_vs_dc} show that DiffPoison is the strongest attack at $\epsilon = 16/255$ in every setting, flipping $28/50$ targets on CIFAR-10, $25/50$ on the SongUNet DC, and $28/50$ on CIFAR-100, compared with at most 7/50 on CIFAR-10, 2/50 on SongUNet, and 20/50 on CIFAR-100.
At the budget of $\epsilon = 8/255$, its advantage is small on both CIFAR-100 (13/50 vs. 12/50 for Bullseye Polytope) and CIFAR-10 (5/50 vs. 4/50).
\end{addedtext}

\begin{figure}[t]
    \centering
    \includegraphics[width=\mainfigw{0.65}]{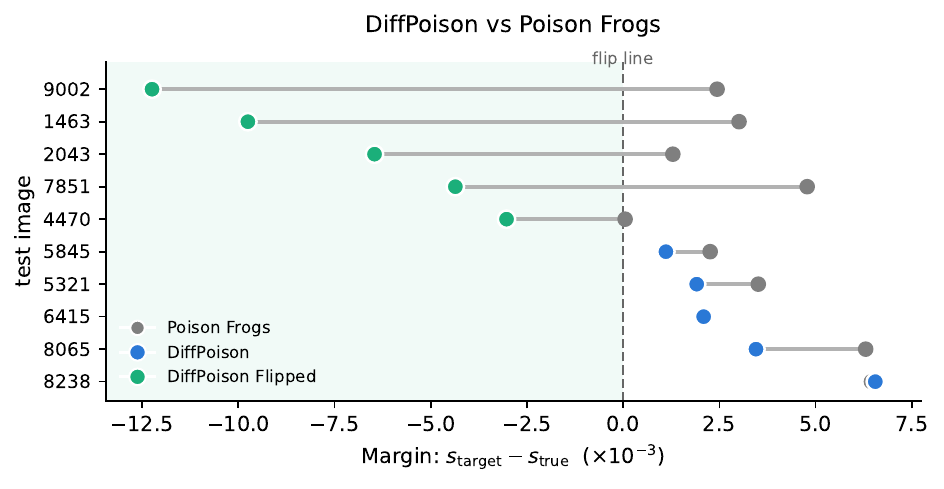}
    \Description{Margins of ten target images under DiffPoison and Poison Frogs; DiffPoison moves most margins further toward the adversarial class.}
    \caption{Margin $M(x_t)$ of 10 target images under DiffPoison and Poison Frogs at $\epsilon = 16/255$.}
    \label{fig:diffpoison_vs_pf}
\end{figure}

\paragraph{Margin comparison of DiffPoison and Poison Frogs.}
Figure~\ref{fig:diffpoison_vs_pf} illustrates the margin (Eq.~\eqref{eq:margin}) of 10 of the target images of Table~\ref{tab:rn_vs_dc} at the $\epsilon = 16/255$ attack budget, comparing DiffPoison with Poison Frogs. A lower margin indicates a stronger push toward the target class. DiffPoison shifts the margin further toward the adversarial class than Poison Frogs. Even for the five targets that are not flipped, the margin moves closer to the decision boundary, which suggests that a larger budget or more poisons would flip additional targets.

\begin{addedtext}
\subsection{DiffPoison Component Ablation}
\label{app:ablation}

We ablate DiffPoison's three components by removing one at a time and measuring the
rise in the mean residual margin $\overline{M}=\mathbb{E}[\,s_{\mathrm{target}}-s_{\mathrm{true}}\,]$
over 20 target images on CIFAR-10 DC, $k{=}1000$.

\begin{table}[t]
\centering
\newcolor
\caption{Leave-one-out component ablation of DiffPoison. Margins in $10^{-3}$, $\epsilon$ in units of $1/255$. The 20 images in this ablation differ from those in Table~\ref{tab:rn_vs_dc}.}
\label{tab:ablation}
\setlength{\tabcolsep}{6pt}
\begin{tabular}{l cc cc}
\toprule
 & \multicolumn{2}{c}{$\epsilon{=}8$} & \multicolumn{2}{c}{$\epsilon{=}16$} \\
\cmidrule(lr){2-3} \cmidrule(lr){4-5}
\textbf{Component removed} & $\Delta\overline{M}$ & \% & $\Delta\overline{M}$ & \% \\
\midrule
Multi-$\sigma$ noising   & $+0.93$ & 47\% & $+6.1$ & 54\% \\
Multi-layer collision    & $+0.63$ & 32\% & $+2.1$ & 19\% \\
Proximity selection      & $+0.41$ & 21\% & $+3.1$ & 27\% \\
\bottomrule
\end{tabular}
\end{table}

The results show that the most effective factor is the multi-$\sigma$ component at both budgets, the second is multi-layer collision at $\epsilon=8/255$ and proximity selection at $\epsilon=16/255$. This shows the gain is not simply from colliding at stronger encoder layers: with the same encoder layers but no multi-$\sigma$ collision, DiffPoison flips 0/20 targets. Please note that the difference in flip rates between Table~\ref{tab:rn_vs_dc} and the ablation table is due to the selection of different images.
\end{addedtext}

\newcommand{\experimentaldetails}{%
\section{Experimental Details}
\label{app:experimental_details}

\begin{addedtext}
For targeted clean-label attacks (Table~\ref{tab:rn_vs_dc}) and backdoor attacks (Table~\ref{tab:sleeper}, Figure~\ref{fig:badnets}), we use a fine-tuning protocol in which a clean model (both ResNet and DC) is pretrained to match the clean accuracy and then fine-tuned on the poisoned training set, with success measured on the fine-tuned victim. For label flipping (Table~\ref{tab:label-flip}) and indiscriminate attacks (Table~\ref{tab:indiscriminate}), the victim is trained from scratch on the fully poisoned dataset.

Our criterion for selecting the predicted class, and hence the flip count in Table~\ref{tab:rn_vs_dc}, is the lowest reconstruction score across all classes (Eq.~\eqref{eq:dc_argmin}) and a flip counts only if the argmin is $y_\text{adv}$. We introduced the pairwise margin (Eq.~\eqref{eq:margin}) only as an analysis quantity for some experiments, such as decision margin evaluation and comparing DCs with ResNets, since ResNets produce logits rather than per-class reconstruction errors and have no lowest-score class. In all targeted experiments, the adversarial class is the class with the second-lowest reconstruction score for DC and the second-highest logit for ResNet.

For Table~\ref{tab:rn_vs_dc}, we used the same images across both models and different attacks. We used 5 ``selection'' seeds, each selecting 10 images. We also used 3 seeds for attacking each image, and we counted a flip only when the majority of the 3 seeds flipped.
As a variability check across the 5 selection seeds on CIFAR-100 ($\epsilon=16/255$), DiffPoison flips 8/10, 4/10, 7/10, 6/10, and 3/10.
\end{addedtext}

The experiments are conducted with an RTX PRO 6000 Blackwell. Most of the experiments use multiple seeds for evaluation in majority. For diffusion classifiers the scheduler is log-spaced noise scales ($\sigma$) in [0.1, 2.0] range.

\new{The CIFAR-10 DC has $\approx$ 95.3 M parameters, the SongUNet DC $\approx$ 55.7 M parameters, the CIFAR-100 DC has $\approx$ 55.8 M parameters, and the ResNet-18 has $\approx$ 11.2 M parameters, which are all fully fine-tuned. For each attack we fine-tuned the victim until its result stops changing or converges, which for DiffPoison, Poison Frogs and Bullseye Polytope is 15 epochs and 40 epochs for Witches' Brew, and 200 epochs for MetaPoison.} \new{Each attack is crafted until its optimization objective plateaus, i.e., until the objective changes by less than 5\% of its total change over a window of $P = 20$ steps. The chosen step counts (DiffPoison 150, Witches' Brew 250, MetaPoison 60, Bullseye Polytope 60) all lie at or beyond this convergence point. Our experiments showed that increasing the number of crafting steps beyond these does not further improve the attack, as the attack has converged and the flip rate remains unchanged.}

For all fine-tuning experiments, the DC victim is optimized with Adam
($\beta_1 = 0.9$, $\beta_2 = 0.999$, $\epsilon = 10^{-8}$) at a constant
learning rate of $2 \times 10^{-4}$, batch size 125, with no learning-rate
schedule and no data augmentation. An exponential moving average of the
weights (decay 0.999) is maintained and used for classification. The
ResNet-18 victim is fine-tuned with SGD (learning rate 0.01, momentum 0.9,
weight decay $5 \times 10^{-4}$), batch size 128, with no data augmentation
during fine-tuning. For the indiscriminate experiments, the DC victim is trained from scratch with
Adam at a learning rate of $3 \times 10^{-4}$ (with a 200-kimg linear warm-up),
gradient-norm clipping at 1.0, batch size 128, no data augmentation, and an
exponential moving average of the weights, for 20,000 kimg.

\subsection{MetaPoison}\label{app:metapoison}

For MetaPoison, we use the same default values reported by the paper, 2 unroll steps, 60 outer steps, and 24 surrogate models. And on top of them, we add DC-specific adaptations to make the attack as strong as possible: we use an EOT of 24, and for each reconstruction scoring, we add 12 noise draws. Our goal is based on margin error, instead of a cross-entropy/logit margin. For stability purposes, we freeze the crafting part to overcome the extra randomness.

\begin{figure}[H]
    \centering
    \includegraphics[width=\appfigw{0.65}]{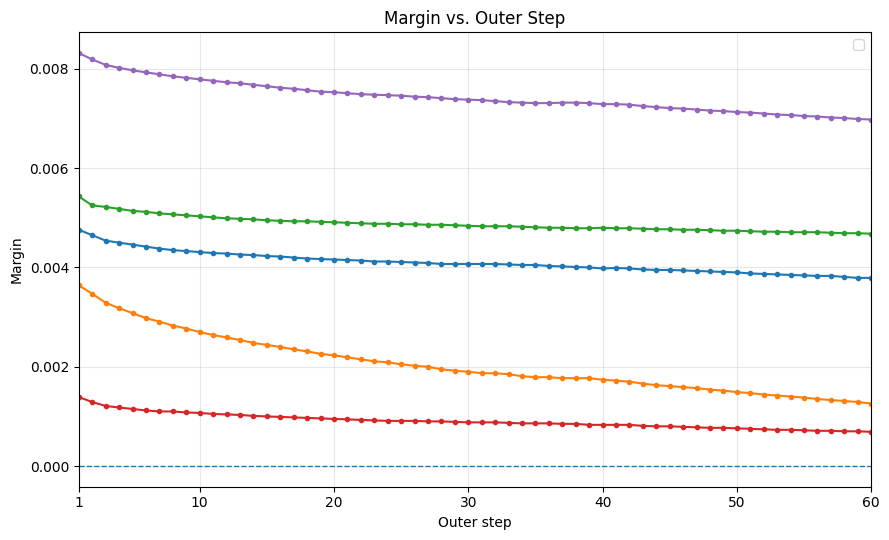}
    \Description{Line plot of the decision margin of five target images over 60 MetaPoison outer steps; the margins decrease but stay positive.}
    \caption{Margin of 5 targeted images in outer step under MetaPoison attack.}
    \label{fig:meta_margin}
\end{figure}

Figure~\ref{fig:meta_margin} shows the margin of 5 different images over 60 outer steps for a MetaPoison attack of $\epsilon = 16/255$ for 1000 poison images. The margin decreases over larger poison steps but does not change to a negative number for a flip, demonstrating the diffusion classifier's robustness against the MetaPoison attack. To overcome this resistance, increasing the unroll makes the attack stronger, however it leads to a larger computation graph requiring larger amounts of VRAM for GPUs.

\subsection{Gradient Matching}\label{app:gradient_matching}
\label{app:gradmatch_dc}

We adapt Witches' Brew gradient matching~\citep{geiping2021witches} to the diffusion classifier, keeping the attack's
objective identical to the original: minimize the poison loss $B = 1-\cos(g_{\mathrm{poison}},
g_{\mathrm{target}})$. The only change is what the two gradients are, since the DC has no logit head:
the \emph{target} gradient is $g_{\mathrm{target}}=\nabla_\theta\,[\,S_{\mathrm{target}}(x_t) -
S_{\mathrm{true}}(x_t)\,]$ (the gradient of the DC's class-margin, pushing $x_t$ toward the adversarial
class), and the \emph{poison} gradient is $g_{\mathrm{poison}}=\nabla_\theta\,\mathcal{L}_{\mathrm{EDM}}
(x_b+\delta)$ (the gradient of the DC's own training loss on the poisons).

The attack setup is base-256 DC at $95\%$ clean accuracy, $k{=}1000$ target-class poisons, $\epsilon =
16/255$, $250$ outer steps, poison gradient averaged over a fixed noise draw, and target margin estimated
with EOT. After crafting, we fine-tune a fresh victim from the clean checkpoint for $40$ epochs and
evaluate the target over $3$ seeds (majority vote), on \new{50} eligible targets.

The alignment $\cos(g_{\mathrm{poison}}, g_{\mathrm{target}})$ rises from $\sim\!0.1$ to a plateau of $\sim\!0.45$
(best $\sim\!0.7$), Figure~\ref{fig:gradmatch_dc}. The robustness is therefore not a failure to optimize the attack: the
aligned training gradient simply does not translate into a decision shift for the diffusion classifier.

\begin{figure}[H]
\centering
\includegraphics[width=\appfigw{0.68}]{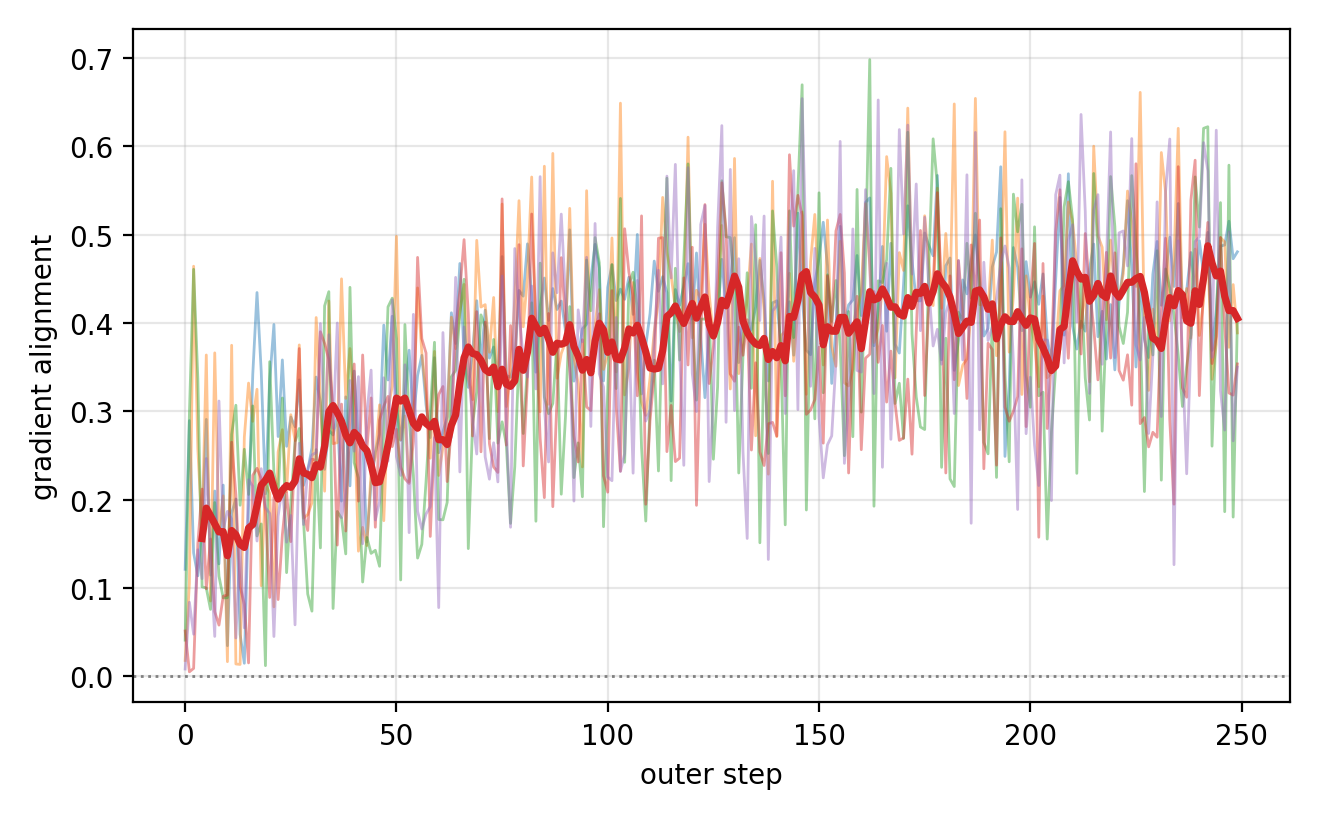}
    \Description{Gradient alignment between poison and target gradients rising over outer steps for several target images, while the victim margin barely changes.}
\caption{Gradient matching on the DC ($\epsilon=16/255$, $k=1000$) for different images with different colors. The gradient
alignment $\cos(g_{\mathrm{poison}},g_{\mathrm{target}})$ climbs over outer steps (the attack is
optimizing).}
\label{fig:gradmatch_dc}
\end{figure}

\subsection{Impact of EOT}
\label{app:eot}
\new{All targeted attacks in Table~\ref{tab:rn_vs_dc} are crafted against the expectation over the DC's noise rather than a single noise draw. MetaPoison and Witches' Brew average the DC's margin over EOT noise draws when computing the attack objective (\appwords~\ref{app:metapoison} and~\ref{app:gradient_matching}), and the feature-collision attacks average the collision loss over noise draws. DiffPoison uses $R=2$ draws at each of its $K=16$ noise levels (Eq.~\eqref{eq:collision}). The DC itself also averages over $\sigma$ and $\boldsymbol{\eta}$ at inference (Eq.~\eqref{eq:dc_score}).}

A stochastic classifier can appear robust simply due to noisy gradients. \citet{athalye2018obfuscated} showed that it can be verified easily by increasing the number of expectation-over-transformation (EOT) budget. We test this phenomenon by crafting a feature collision attack at different EOTs and measuring the push toward the target class. The results show that more than 1 EOT can help the attack, but not as expected as EOT impact rather ensemble effect, this can be verified by observing that the push in 8 and 16 EOTs has not only no more impact but also a lower push in 16 compared to 8, as illustrated in Figure~\ref{fig:eot}.

\begin{figure}[H]
    \centering
    \includegraphics[width=\appfigw{0.565}]{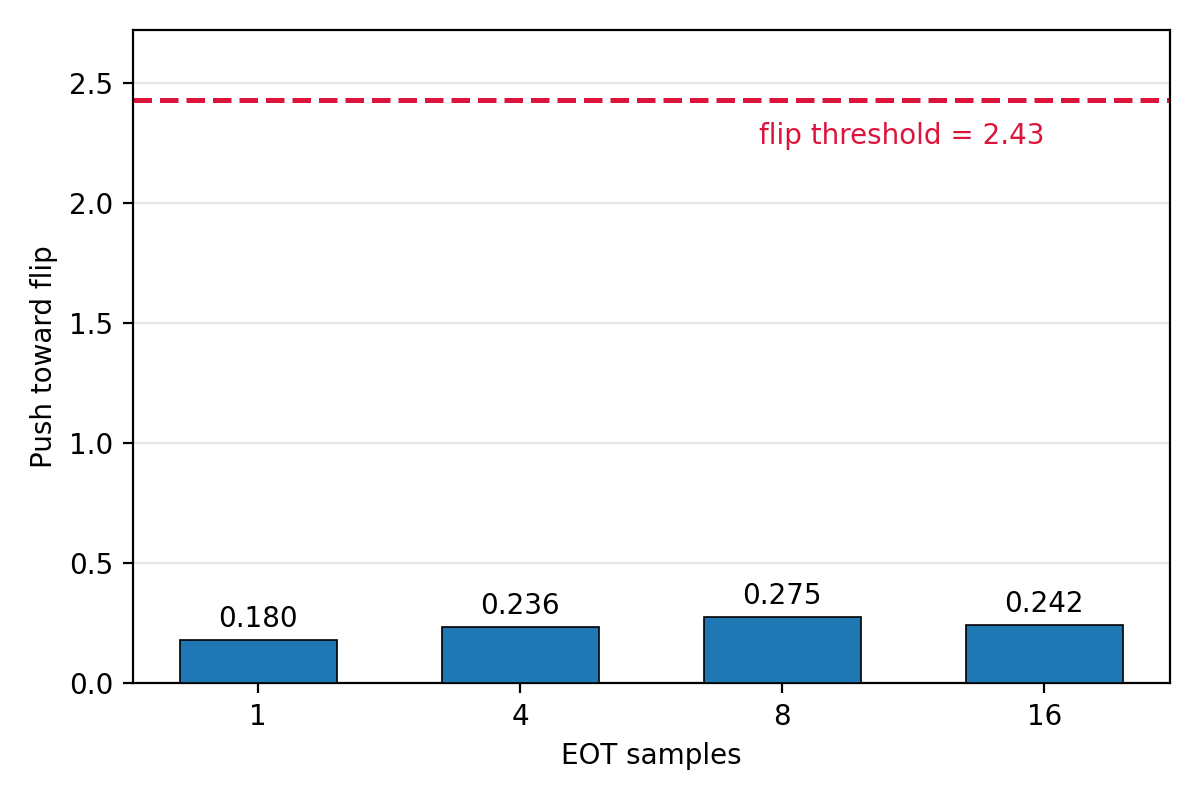}
    \Description{Bar chart of the attack's push toward the target class for EOT budgets of 1, 4, 8 and 16.}
    \caption{Attack push toward the target class at increasing EOT budget.}
    \label{fig:eot}
\end{figure}

\subsection{Diffusion Classifier Margin Shift Evaluation}\label{app:margin_shift}

We conduct an experiment to measure the diffusion classifier's safety margin (distance of $x_t$ from a flip on the \emph{clean} model), which is $S_{\mathrm{target}} - S_{\mathrm{true}}$ for DC and (best-other logit) $-$ (target logit) for a ResNet model. Also, we measure the push strength (how much the poison reduced that safety margin). These two metrics live on different scales, so we normalize them by dividing each by its standard deviation to make them comparable. \new{We also report the clean margin and the push separately. For ResNet-18, $-\Delta M/\sigma_M$ is 2.77 and $M_{\text{clean}}/\sigma_M$ is 2.62, while for DC, these values are 1.118 and 2.374, respectively.}

\begin{figure}[H]
    \centering
    \includegraphics[width=\appfigw{0.65}]{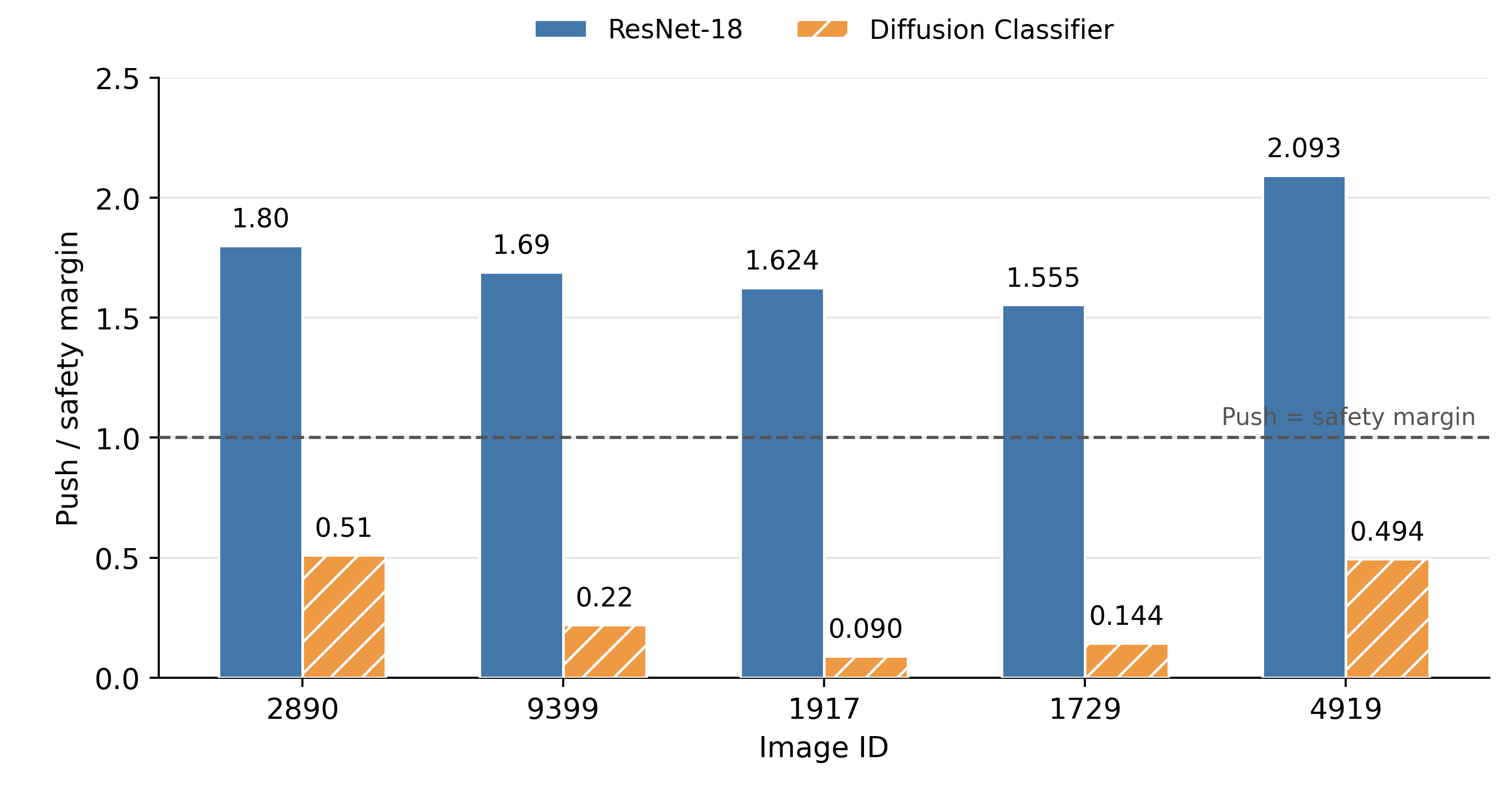}
    \Description{Push-to-safety-margin ratios of target images for ResNet-18 and the diffusion classifier.}
    \caption{Push to safety margin ratios under multi-layer feature-collision poisoning ($k=1000$, $\epsilon=8/255$).}
    \label{fig:push_margin}
\end{figure}

Results show that the DC does not have a larger margin. \new{Its normalized clean margin (2.374) is smaller than ResNet-18's (2.62). Instead, its normalized push is about $2.5\times$ weaker (1.118 vs. 2.77). For ResNet-18, the push exceeds the margin, and for the DC it reaches less than half of it.} Despite a smaller margin, the result is consistent with diffusion denoising weakening the push.

\subsection{Poison Influence Propagation for a Targeted Clean-Label Attack} \label{app:propagation}

This experiment aims to test whether the model memorizes the poisoned images as a group of extra noise that does not touch the feature space and therefore has no impact on the target image's misclassification, or whether the model's prediction
changes not only on the poisoned training images but on the target image as
well.

We set margin $M$ as a metric for this evaluation, that $\Delta M < 0$ means the poison successfully pushed the model to favor the target class. $\Delta M \approx 0$ means the poison did not affect that image.

To compute the propagation magnitude, we measure $\Delta M({\mathrm{poison}})$. This computes the poison images' shift after we trained our model (how much the model's decision for the poison images changed). We also measure how much of this shift transfers to the target image, $\Delta M(x_t)$. The ratio between these shows us the percentage of propagation:
\begin{equation}
\gamma = \frac{\Delta M(x_t)}{\Delta M(\mathrm{poison})}
= \frac{-0.00086}{-0.00115}
= 0.75 .
\end{equation}

So, $75\%$ of the shift on the training poison points propagates to the target
$x_t$.

\subsection{Layer Ablation Study} \label{app:diffpoison_ablation}
For layer selection, we rank the candidates of U-Net layers by their impact on the feature collision for the push they make toward diffusion classifier's decision.

\begin{figure}[H]
    \centering
    \includegraphics[width=\appfigw{0.65}]{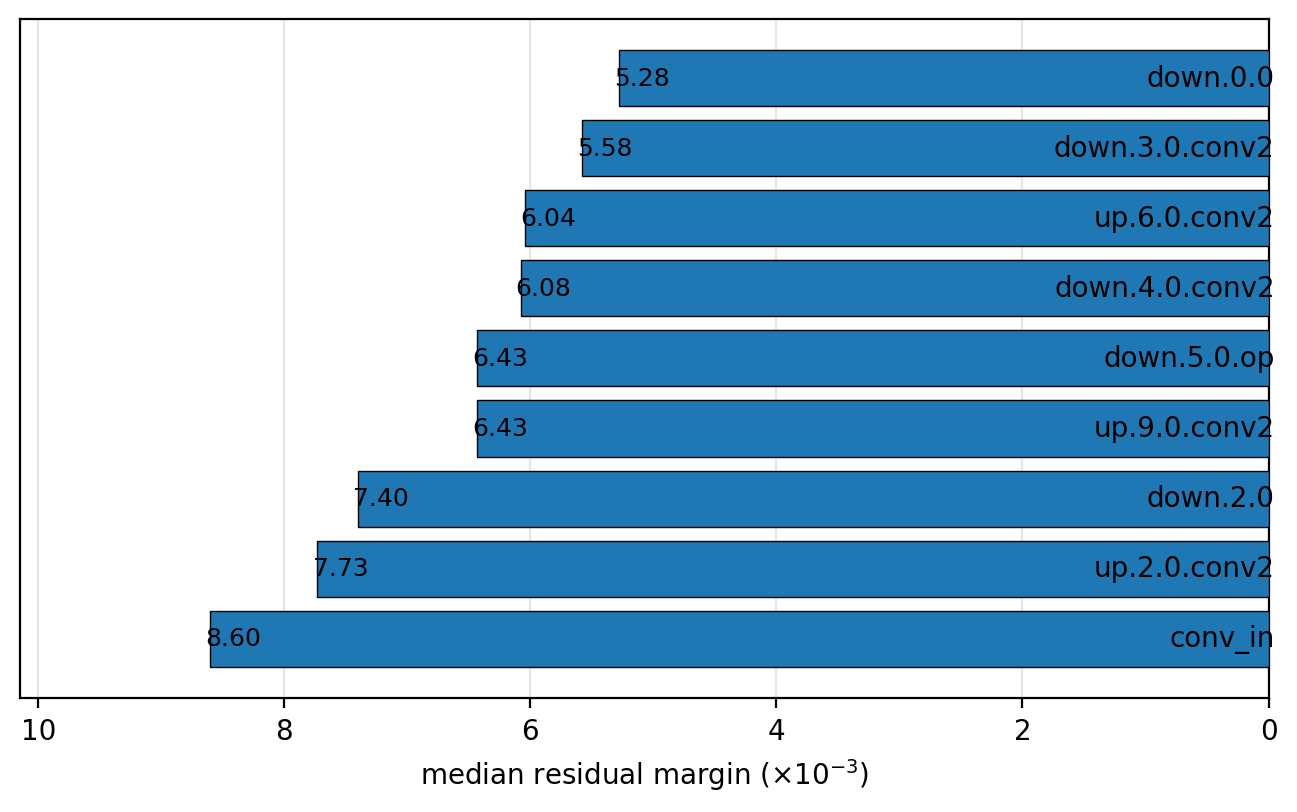}
    \Description{Margin push of single-layer feature collision at different U-Net encoder and decoder layers.}
    \caption{Margin push toward different encoder and decoder layers.}
    \label{fig:margin_push}
\end{figure}

Figure~\ref{fig:margin_push} shows per-layer push under single-layer feature collision for different encoder and decoder layers. The lower the value, the stronger the attack: encoders show a stronger impact in DCs.

\subsection{Craft Time}
\label{app:crafttime}

Table~\ref{tab:craft-time} reports per-image crafting cost. The victim fine-tuning stage is excluded as it is identical across attacks, and craft time is independent of $\epsilon$. Two points stand out. First, DiffPoison is both stronger and cheaper than the Poison Frogs baseline (1412 s vs. 4260 s): Poison Frogs collides at a near-output \emph{decoder} layer, forcing a full forward and backward pass through the entire U-Net every step, whereas DiffPoison collides at \emph{encoder} layers and terminates the forward pass early at the deepest collision site, more than offsetting its added multi-$\sigma$, multi-layer collisions. Second, Gradient Matching is by far the cheapest ($\approx$95 s) because it optimizes a gradient-alignment objective over a small fixed poison minibatch rather than colliding all $k$ poisons across the noise band at every step but, as Table~\ref{tab:rn_vs_dc} shows, it still flips at most 7/50 targets on the DC.

\begin{table}[H]
\centering
\caption{Per-image crafting cost of clean-label attacks on the diffusion classifier
(CIFAR-10, $k=1000$ poisons, $\epsilon=16/255$, single GPU). Times are in
seconds and for the crafting stage only.}
\label{tab:craft-time}
\begin{tabular}{lrc}
\toprule
Attack & Craft time (s) & Relative \\
\midrule
Gradient Matching (Witches' Brew)  & 95    & 0.07$\times$ \\
DiffPoison (ours, encoders)           & 1412 & 1.0$\times$ \\
Poison Frogs (decoder)      & 4260 & 3.0$\times$ \\
Bullseye Polytope                        & 6200 & 4.4$\times$ \\
MetaPoison                           & 12300 & 8.7$\times$ \\
\bottomrule
\end{tabular}
\end{table}
}

\begin{addedtext}
\section{Conclusion}
We showed that diffusion classifiers are more robust than the accuracy-matched ResNet models in targeted clean-label, backdoor, and indiscriminate poisoning, but not in label flipping. This robustness is not from larger margins, but rather because the poison shifts the DC's decision margin less. However, we showed that DCs are not that robust by introducing a new attack called DiffPoison. We tested this attack on different datasets and DC architectures, and it outperforms the other attacks at $\ell_\infty=16/255$. In 2\% poisoned CIFAR-10 training data at $\ell_\infty=16/255$, it \new{flips 28/50 targets}, whereas existing targeted clean-label attacks succeed on at most \new{7/50 targets}. Also, on CIFAR-100, at the attack budget of $\ell_\infty=16/255$, it flips 28/50 targets, compared to at most 20/50 for other attacks.

\paragraph{Future work.} A natural next step would be to build defenses designed for diffusion classifiers, instead of relying on their built in robustness. Since DiffPoison works by colliding representations inside the U-Net, defenses could try to detect these collisions during training or filter the poisons from the data beforehand.

\end{addedtext}

\section*{AI Use Statement}

We used generative AI tools (ChatGPT and Claude) for language editing, manuscript organization, and feedback on experimental interpretation. The research questions, implementation, experiments, results, and final scientific judgments were produced and verified by the authors. We reviewed all AI-assisted edits and take full responsibility for the final content.

\printbibliography

\appendix
\experimentaldetails

\end{document}